\documentclass[10pt,twocolumn,letterpaper]{article}
\ifdefined\pdfinfoomitdate\pdfinfoomitdate=1\fi
\ifdefined\pdfsuppressptexinfo\pdfsuppressptexinfo=15\fi
\usepackage[letterpaper,margin=0.89in,top=0.82in,bottom=0.86in,columnsep=0.26in]{geometry}
\usepackage[T1]{fontenc}
\usepackage{times}
\usepackage{microtype}
\usepackage{graphicx,amsmath,amssymb}
\usepackage{booktabs,multirow,array}
\usepackage{enumitem,algorithm,algpseudocode}
\usepackage{titlesec}
\usepackage[font=small,labelfont=bf,labelsep=period]{caption}
\usepackage[numbers,sort&compress]{natbib}
\usepackage{xcolor}
\definecolor{linkblue}{HTML}{175B82}
\usepackage[breaklinks,colorlinks,allcolors=linkblue]{hyperref}
\usepackage[capitalize,nameinlink,noabbrev]{cleveref}
\DeclareMathOperator*{\argmin}{arg\,min}

\titleformat{\section}{\large\bfseries}{\thesection}{0.55em}{}
\titleformat{\subsection}{\normalsize\bfseries}{\thesubsection}{0.55em}{}
\titlespacing*{\section}{0pt}{2ex plus .3ex minus .2ex}{1ex}
\titlespacing*{\subsection}{0pt}{1.7ex plus .2ex minus .2ex}{.85ex}
\titlespacing*{\paragraph}{0pt}{1.4ex plus .25ex minus .15ex}{.5em}
\newenvironment{evidencequote}
  {\begin{list}{}{\setlength{\leftmargin}{1em}\setlength{\rightmargin}{1em}}\item\relax\small}
  {\end{list}}
\makeatletter
\providecommand{\@LN}[2]{}
\makeatother

\renewenvironment{abstract}
  {\centerline{\large\bfseries\abstractname}\smallskip\itshape\noindent}
  {\par}

\newcommand{\papertitle}{Grounding Video Understanding in 4D Motion Evidence}
\newcommand{\projecturl}{https://xuejunzhang2002.github.io/4d-motion-evidence/}
\title{\papertitle}
\author{
  \textbf{Xuejun Zhang}\qquad \textbf{Jiateng Liu}\qquad
  \textbf{Jeonghwan Kim}\qquad \textbf{Cheng Qian}\\[4pt]
  \textbf{Jiarui Yao}\qquad \textbf{Hui Ren}\qquad \textbf{Heng Ji}\\[8pt]
  {\large University of Illinois Urbana-Champaign}\\[5pt]
  \href{mailto:xuejunz2@illinois.edu}{\texttt{\normalsize\bfseries xuejunz2@illinois.edu}}
  \quad\textcolor{gray}{\textbar}\quad
  \href{\projecturl}{\raisebox{-0.2\height}{\includegraphics[height=1.08em]{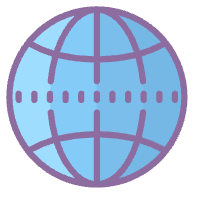}}\hspace{0.3em}\normalsize\textbf{Project Page}}
}
\date{}
\makeatletter
\renewcommand{\@maketitle}{
  \centering
  \vspace*{21pt}
  {\fontsize{19.5}{23}\selectfont\bfseries\@title\par}
  \vspace{18pt}
  {\fontsize{13}{15}\selectfont\@author\par}
  \vspace{17pt}
}
\makeatother
\hypersetup{
  pdftitle={\papertitle},
  pdfauthor={Xuejun Zhang, Jiateng Liu, Jeonghwan Kim, Cheng Qian, Jiarui Yao, Hui Ren, Heng Ji}
}

\begin{document}
\maketitle
\linespread{1.01}\selectfont
\begin{abstract}
Despite recent advances in video understanding, vision-language models (VLMs) still struggle to understand and reason about motion. A key challenge is establishing how a scene changes across frames and connecting those dynamics to the objects and events referenced by a question. To address this challenge, we propose a training-free framework that grounds video understanding in motion evidence from a frozen 4D perception model. Our query grounding localizes the relevant objects over time, while object-initialized point tracking establishes correspondences across frames. These correspondences support measuring the motion of these objects and how it changes over the video. We further incorporate camera motion and organize these complementary observations into query-grounded motion evidence. By connecting geometric measurements to the objects and events in the question, this evidence provides VLMs with an explicit basis for motion reasoning alongside the video's visual context. Experiments across five video benchmarks and five VLMs demonstrate substantial gains in motion understanding and reasoning, outperforming visual prompting and supervised fine-tuning on average. Averaged over these models, accuracy increases from 31.27\% to 40.15\% on TOMATO, and macro AP on CameraBench increases from 33.70\% to 60.21\%. Further analyses show that explicit directional meaning and quantitative magnitude are complementary, highlighting the importance of how geometric information is organized for language-based reasoning. The project page is available at \url{https://xuejunzhang2002.github.io/4d-motion-evidence/}.
\end{abstract}

\section{Introduction}
\begin{figure}[t]
\centering
\includegraphics[width=\linewidth]{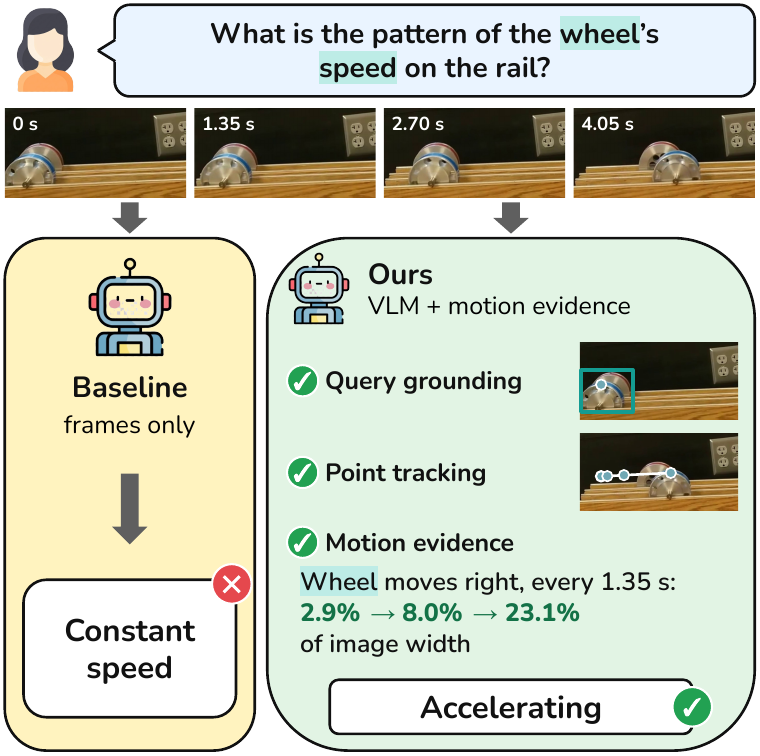}
\caption{\textbf{Motion evidence for video understanding.} From the same video, the Baseline answers that the wheel moves at constant speed. Our method grounds the queried wheel, tracks it with a frozen 4D perception model, and supplies the measured displacement as motion evidence. With this evidence, the same frozen VLM answers correctly.}
\label{fig:teaser}
\end{figure}

Understanding motion is essential to interpreting events and interactions in video. Recent vision-language models (VLMs) have made substantial progress in video captioning and question answering~\cite{qwen25vl,qwen3vl,internvl3}. Despite these advances, understanding and reasoning about motion remain challenging, limiting their ability to interpret dynamic scenes~\cite{tomato,vlm4d,camerabench}. To close this gap, existing methods train VLMs with motion-centric or geometry-aware supervision~\cite{favorbench,vgllm,rgpt,fourdpqa,mass}, or mark motion cues on the input frames as visual prompts at inference time~\cite{map,motionsight,seetrek}, or equip VLMs with expert models as tools for spatial reasoning~\cite{visra,think3d}. Other methods ground the objects or moments that a query refers to~\cite{transtr,groundmore}, but without relating them to geometric measurements. What is still missing is grounding that links geometric information to the object referenced by the query and to its spatial change over time.

As shown in \cref{fig:teaser}, without geometric information and the corresponding grounding, the VLM misjudges an accelerating wheel as moving at constant speed. Answering such a query requires grounding the object it refers to, tracking this object across frames, and measuring how its position changes over time. 4D visual geometry priors thus offer a way to improve motion understanding by capturing scene structure and changes across video frames~\cite{l4p}. This information complements the semantic representations used by VLMs. For video question answering, geometric measurements can provide evidence about the objects and events described in the query. Their interpretation depends on identifying which object was observed and during which part of the video. Grounding these references makes it possible to organize motion measurements into evidence that the VLM can use to answer the question.

\begin{figure*}[t]
\centering
\includegraphics[width=\textwidth]{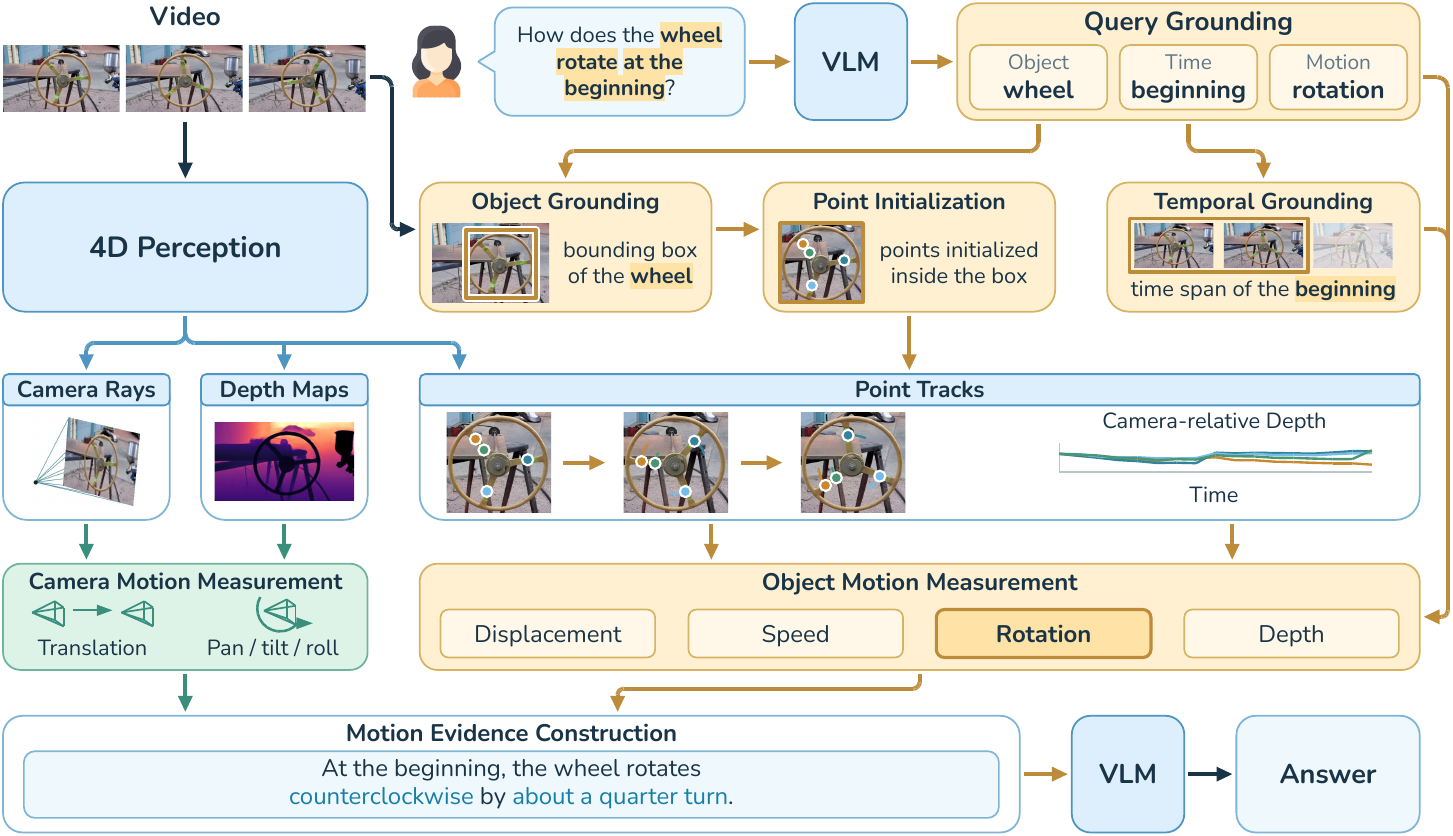}
\caption{\textbf{Overview of our training-free motion-evidence framework.} Query grounding identifies the requested motion property, relevant object, and time span. A pretrained 4D perception model provides camera rays, depth maps, and point tracks. Separate branches measure camera translation and rotation, and object displacement, speed, rotation, and camera-relative depth. Motion evidence construction aligns these measurements with the grounded query, preserving object, time, and reference-frame context while making direction and magnitude explicit. The VLM uses the resulting evidence together with the original video and query. }
\label{fig:pipeline}
\end{figure*}

In this work, we propose a training-free framework that integrates 4D visual geometry priors into VLMs through query-grounded motion evidence (\cref{fig:pipeline}). Query grounding identifies the relevant objects and time spans, while point correspondence links the same objects across frames. The VLM localizes the objects that the query refers to, and a frozen 4D perception model follows them through the video, so that geometry is measured according to what the query asks about (\cref{sec:grounding}). We use these spatial and temporal references to construct motion evidence from object trajectories and camera geometry. This evidence states each measurement explicitly, with its object, time span, direction, and magnitude, which turns geometric quantities into a form that the VLM can reason over. VLMs combine this evidence with the visual context in the original video to support motion understanding and reasoning.

Experiments on five motion and temporal reasoning benchmarks show improvements across five different models. Averaged over these models, accuracy increases from 31.27\% to 40.15\% on TOMATO and from 53.02\% to 56.39\% on VLM4D, and macro AP on CameraBench increases from 33.70\% to 60.21\%, outperforming visual prompting, caption-based inference, and supervised fine-tuning. Further analyses show that answer quality depends on where the measurements are taken, as evidence that does not come from the queried object is far less effective. Following the object over time and keeping the magnitudes and local intervals of its motion are needed as well. It also depends on how the measurements are expressed. Together, these results suggest that frozen VLMs can make effective use of geometric measurements once the measurements are grounded in the query and expressed in a suitable form.

Our contributions are as follows:
\begin{itemize}[leftmargin=*,itemsep=2pt,topsep=3pt]
    \item A training-free framework that grounds video understanding in motion evidence derived from 4D visual geometry priors.
    \item A grounding design that links geometric measurements to the object referenced by the query and to its spatial change over time, and expresses them as explicit motion evidence.
    \item Evaluations on five benchmarks and five VLMs that show consistent gains in motion understanding, together with analyses of how motion information, including its grounding, content, and expression, affects the reasoning of VLMs.
\end{itemize}

\section{Related work}

\noindent\textbf{VLMs for motion understanding.}
Vision-language models (VLMs) such as the Qwen-VL series, LLaVA-OneVision, and InternVL3 support general video question answering~\cite{qwen25vl,qwen3vl,llavaonevision,internvl3}, yet they still struggle to identify fine-grained changes in motion, such as a reversal in direction or a change in speed~\cite{motionbench,tomato}.
TVBench tests whether answers require temporal information~\cite{tvbench}, while VLM4D probes translation, rotation, and perspective~\cite{vlm4d}. Broader video benchmarks include MVBench, Video-MME, and TempCompass~\cite{mvbench,videomme,tempcompass}.
ChaChaBench isolates basic camera movements in controlled scenes~\cite{chachabench}, and CameraBench examines how those movements interact with scene content in real videos~\cite{camerabench}.
One approach is to supply additional evidence at inference time.
LLoVi answers from segment captions~\cite{llovi}, Motion-as-Prompt extends visual prompting~\cite{som} and overlays point trajectories on selected frames~\cite{map}, and MotionSight uses visual spotlighting and motion blur to emphasize object and camera motion~\cite{motionsight}.
MotionHalluc takes a quantitative approach, using kinematic measurements to verify candidate descriptions of differences between paired videos~\cite{motionhalluc}. Tool-based methods call external modules to answer visual queries~\cite{vipergpt,videoagent,visra,think3d}.

\noindent\textbf{Geometric perception for video reasoning.}
Measuring motion from video should require a reference frame because an object's displacement in the image depends on both object and camera motion.
Point trackers establish correspondences across frames~\cite{tapir,cotracker,cotracker3}, feed-forward models recover geometry and camera motion~\cite{dust3r,monst3r,vggt}, and L4P jointly estimates tracks, depth, and camera rays~\cite{l4p}.
Geometry-aware VLMs incorporate 3D visual priors~\cite{spatialvlm,spatialrgpt,vgllm}, distill region-level 4D features~\cite{rgpt}, or use camera pose to reason from a specified viewpoint~\cite{camcue}.
Two approaches connect geometry more directly to motion understanding.
4DP-QA uses trajectories in a fixed reference frame to supervise object-motion reasoning under camera movement~\cite{fourdpqa}.
MASS encodes depth and tracked object dynamics as language inputs and fine-tunes VLMs for physics questions~\cite{mass}.
Our approach retains the reference frame of each observation and supplies projected object motion and camera motion as separate measurements at inference time.

\noindent\textbf{Spatiotemporal grounding for motion reasoning.}
Even for the same object and time interval, questions about speed and rotation require different measurements of the trajectory.
TranSTR selects question-relevant objects and moments to support an answer~\cite{transtr}, while GroundMoRe asks models to identify the moving entity described by a question through spatiotemporal segmentation~\cite{groundmore}.
Motion-o links object locations across time and trains a VLM to express trajectory properties such as direction and speed change~\cite{motiono}.
We use the question to select a measurement from the grounded tracks. For a rolling wheel, we assess changes in speed by comparing distances traveled over equal time intervals and estimate in-plane rotation from changes in the configuration of tracked points.
The resulting evidence states whose motion was measured, over what interval, in which direction, and by how much, allowing a frozen VLM to interpret it alongside the original video.

\section{Method}
\label{sec:method}

Our framework uses 4D visual geometry priors to provide motion evidence for video understanding. It connects geometric measurements to the queried objects as they move through the video, providing evidence alongside the video for VLM reasoning. As shown in \cref{fig:pipeline}, query grounding establishes what to measure and where, while 4D perception captures scene geometry and motion across frames. The 4D perception model is frozen and predicts point tracks, depth, and camera rays.

\subsection{Query grounding and point correspondence}
\label{sec:grounding}
The VLM first grounds the query in the video. It identifies what the query asks about and localizes the corresponding objects across the video. These grounding results determine where the 4D perception model tracks and which measurements are used.

\paragraph{Query grounding.}
The VLM reads the query and identifies the objects it refers to, its temporal reference, and the motion property it asks about. In \cref{fig:pipeline}, these are the wheel, the beginning of the video, and rotation. This step uses the query without its answer choices, so it specifies what to observe without predicting the answer.

\paragraph{Object and temporal grounding.}
The VLM then locates these references in the video. For each object, it predicts a bounding box in a frame where the object is visible, which marks where tracking starts. It then localizes the same object again at evenly spaced later frames. These localizations follow the object through the video. They give its position at each of these moments and keep the measurements tied to the queried object as the scene changes. A temporal reference, such as the beginning of the video or a described event, is resolved to a time span, and the whole video is used otherwise. When the query concerns the camera itself, no object is grounded and the camera measurements are used.

\paragraph{Point initialization.}
To measure both translation and rotation, tracking starts from spatially separated points within the localized box. For object $i$, let $(x_i,y_i)$ be the top-left corner of its box, and $w_i,h_i$ its width and height, all normalized by image dimensions. The initial point positions are
\begin{equation}
 p_i(\alpha,\beta)=
 \begin{bmatrix}x_i+\alpha w_i\\y_i+\beta h_i\end{bmatrix}.
 \label{eq:point_init}
\end{equation}
The fractions $\alpha$ and $\beta$ each take values $0.35$ and $0.65$, placing four points at fixed interior locations. Their displacements describe movement across the image, while changes in their arrangement support rotation estimation.

\paragraph{Point correspondence.}
The 4D perception model tracks these points across frames. For point $j$ of object $i$ at frame $t$, it predicts a normalized image position $p_{ij,t}$, camera-relative depth $z_{ij,t}$, and visibility score. Each tracked point keeps its index across frames. For two frames $s$ and $t$, $\mathcal C_i(s,t)$ contains the indices of points predicted to be visible in both frames, with finite coordinates inside the image. Measurements cover the grounded time spans and their subsegments, which we refer to as local intervals, to retain temporal changes.

\subsection{Object and camera motion measurement}
\label{sec:object}
Given the grounded objects and their tracked points, we measure how each object moves in the image plane and in depth, together with the motion of the camera.

\paragraph{Object displacement and speed.}
Displacement describes the net change in image position between two frames. For object $i$, $d_i(s,t)$ aggregates the corresponding point displacements from frame $s$ to frame $t$ using a coordinate-wise median. Its horizontal and vertical components indicate left/right and up/down movement. Speed instead describes how much distance is covered per unit time. An object that returns to its starting position can have zero net displacement but nonzero speed. The calculation therefore uses path length, the sum of adjacent-frame displacement magnitudes. Between two frames at which the object has been localized, the shift of its box center measures the same displacement for the object as a whole. This estimate does not require the same points to stay visible, and it describes the direction of travel over the whole span and over each local interval. The point tracks provide what the localizations cannot, namely the speed along the path, the rotation, and the change in depth described below.

Within time span $I$, let $\mathcal T_i(I)$ contain indices $t$ for which frames $t$ and $t+1$ share at least two points in $\mathcal C_i(t,t+1)$ and have increasing timestamps. With $\tau_t$ denoting the timestamp of frame $t$ in seconds, displacement, path length, and average screen speed are
\begin{equation}
 \begin{aligned}
 d_i(s,t)&=\operatorname*{median}_{j\in\mathcal C_i(s,t)}(p_{ij,t}-p_{ij,s}),\\
 L_i(I)&=\sum_{t\in\mathcal T_i(I)}\|d_i(t,t+1)\|_2,\\
 v_i(I)&=\frac{L_i(I)}{\sum_{t\in\mathcal T_i(I)}(\tau_{t+1}-\tau_t)}.
 \end{aligned}
 \label{eq:path_speed}
\end{equation}
Here $L_i(I)$ is the cumulative path length used to compute speed, distinct from the net displacement vector $d_i(s,t)$. Speed $v_i(I)$ is expressed in normalized image coordinates per second. Using the same frame pairs for distance and duration excludes unobserved time from the speed denominator. Point-count and coverage thresholds are specified in the supplementary measurement conventions.

\paragraph{Object depth.}
Image displacement does not describe movement along the viewing direction. For this component, the predicted camera-relative depths $z_{ij,t}$ are summarized by the median end-to-start ratio $z_{ij,t}/z_{ij,s}$ over points in $\mathcal C_i(s,t)$ with finite positive depths at both endpoints. The ratio describes relative depth change rather than metric distance. Values below one indicate movement closer to the camera, while values above one indicate movement farther away. This complements the displacement and speed measurements in the image plane.

\paragraph{Object rotation.}
An object can rotate without changing its center position. Rotation in the image plane is therefore estimated from changes in point configuration, allowing translation and scale to vary. For image width $W$ and height $H$, normalized positions are first aspect-corrected as $\bar p=\operatorname{diag}(1,H/W)p$ so that both axes use the same spatial scale. The similarity fit is
\begingroup
\small
\begin{equation}
 (\lambda^*,R^*,\mathbf t^*)=\argmin_{\lambda,R,\mathbf t}
 \sum_{j\in\mathcal C_i(s,t)}
 \|\bar p_{ij,t}-\lambda R\bar p_{ij,s}-\mathbf t\|_2^2,
 \label{eq:rotation_fit}
\end{equation}
\endgroup
where $\lambda>0$ is the scale factor of the tracked point configuration, $R$ a two-dimensional rotation matrix, and $\mathbf t$ a translation vector. The fitted matrix $R^*$ gives the in-plane angle $\operatorname{atan2}(R^*_{21},R^*_{11})$. Positive angles indicate clockwise rotation because image coordinates increase rightward and downward. Fitting uses at least three corresponding points. Adjacent-frame angles are summed to measure accumulated rotation, and the median absolute angle per second gives angular speed. Computing these quantities over local intervals captures changes in rotation direction and speed. The fitted scale $\lambda^*$ is also reported as the change in point spacing. Fitting and temporal-coverage thresholds are given in the supplement.

\paragraph{Camera motion.}
Object tracks describe projected motion, which includes the effects of camera movement. Camera motion is measured to provide evidence about viewpoint changes, without treating object tracks as camera-compensated trajectories. Predicted camera rays and depth maps recover camera rotations $R_t^c$ and centers $c_t$. The 4D perception model processes the video in short overlapping clips. To express their changes in a common reference within each processed clip, poses are measured relative to its initial frame $t_0$. Translation is normalized by the clip's median predicted depth $\bar D$, giving
\begin{equation}
 \begin{aligned}
 \widetilde c_t&=(R_{t_0}^c)^\top(c_t-c_{t_0})/\bar D,\\
 \widetilde R_t^c&=(R_{t_0}^c)^\top R_t^c.
 \end{aligned}
 \label{eq:camera_pose}
\end{equation}
The translation $\widetilde c_t$ is expressed in scene-depth units, while the relative rotation $\widetilde R_t^c$ provides pan, tilt, and roll from the initial viewpoint. Each clip retains its own reference frame and timestamps, rather than joining independent pose estimates into a global trajectory. Pose decoding and numerical checks are specified in the supplement.

\begin{table*}[t]
\centering\small
\setlength{\tabcolsep}{3pt}
\renewcommand{\arraystretch}{1.05}
\begin{tabular*}{\textwidth}{@{\extracolsep{\fill}}llrrrrrr@{}}
\toprule
Backbone & Method & ChaCha & \multicolumn{2}{c}{CameraBench} & TOMATO & TVBench & VLM4D \\
\cmidrule(lr){4-5}
& & Acc. & mAP & Acc. & Acc. & Acc. & Acc. \\
\midrule
\multirow{5}{*}{\shortstack[l]{\textbf{Qwen3-VL}\\\textbf{4B}}} & Baseline & 30.67 & 35.64 & 80.82 & 31.47 & 50.20 & 52.53 \\
 & MaP &30.17 & 33.29 & 79.32 & 32.82 & 50.07 & 53.25 \\
 & LLoVi & 22.67 & 23.71 & 80.28 & 21.90 & 45.53 & 46.37 \\
 & SFT & 27.33 & 38.38 & 78.24 & 35.71 & 48.71 & 54.79 \\
 & Ours & \textbf{56.50} & \textbf{56.87} & \textbf{82.02} & \textbf{40.43} & \textbf{54.69} & \textbf{55.40} \\
\midrule
\multirow{5}{*}{\shortstack[l]{\textbf{Qwen3-VL}\\\textbf{8B}}} & Baseline & 35.67 & 36.10 & 81.60 & 31.40 & 52.52 & 55.95 \\
 & MaP &32.67 & 35.51 & 79.12 & 32.61 & 50.11 & 57.05 \\
 & LLoVi & 29.33 & 27.39 & 82.05 & 22.71 & 44.08 & 46.81 \\
 & SFT & 37.17 & 39.03 & 75.58 & 37.40 & 53.11 & 57.65 \\
 & Ours & \textbf{70.00} & \textbf{60.99} & \textbf{82.75} & \textbf{40.09} & \textbf{56.05} & \textbf{59.91} \\
\midrule
\multirow{5}{*}{\shortstack[l]{\textbf{Qwen2.5-VL}\\\textbf{7B}}} & Baseline & 18.67 & 30.49 & 84.78 & 25.61 & 49.66 & 48.35 \\
 & MaP &22.33 & 27.76 & \textbf{87.43} & 27.02 & 43.67 & 49.34 \\
 & LLoVi & 12.83 & 19.93 & 78.50 & 16.64 & 37.46 & 44.71 \\
 & SFT & 28.83 & 34.56 & 73.66 & 30.26 & 52.24 & 46.92 \\
 & Ours & \textbf{57.33} & \textbf{60.43} & 85.97 & \textbf{34.77} & \textbf{56.42} & \textbf{52.92} \\
\midrule
\multirow{5}{*}{\shortstack[l]{\textbf{InternVL3}\\\textbf{14B}}} & Baseline & 25.83 & 33.57 & 79.29 & 37.60 & 63.76 & 58.76 \\
 & MaP &25.67 & 35.30 & 80.32 & 38.75 & 62.90 & 59.31 \\
 & LLoVi & 29.17 & 24.75 & 80.45 & 25.61 & 53.70 & 50.94 \\
 & SFT & 26.33 & 37.45 & 79.80 & 43.67 & \textbf{65.53} & \textbf{63.22} \\
 & Ours & \textbf{65.67} & \textbf{60.78} & \textbf{81.87} & \textbf{48.65} & 63.81 & 59.03 \\
\midrule
\multirow{5}{*}{\shortstack[l]{\textbf{MiniCPM-V4.5}\\\textbf{8B}}} & Baseline & 23.17 & 32.70 & 73.67 & 30.26 & 49.30 & 49.50 \\
 & MaP &23.50 & 32.29 & 69.61 & 29.72 & 48.66 & 52.15 \\
 & LLoVi & 13.00 & 23.50 & \textbf{84.96} & 23.25 & 43.63 & 50.44 \\
 & SFT & 25.17 & 34.72 & 75.96 & 33.15 & \textbf{51.07} & 52.53 \\
 & Ours & \textbf{58.33} & \textbf{61.99} & 81.00 & \textbf{36.79} & 49.84 & \textbf{54.68} \\
\bottomrule
\end{tabular*}
\caption{\textbf{Video understanding across five answering backbones.} Scores are percentages, with the best result for each backbone and metric in bold. MaP uses trajectory marks, LLoVi uses the same backbone adaptation, and SFT uses seed 42. Ours uses the answering backbone itself for query, object, and temporal grounding, with frozen L4P. Evaluation settings are described in \cref{sec:experiments}.}
\label{tab:main}
\end{table*}

\subsection{Motion evidence construction and answering}
\label{sec:evidence}
Evidence construction turns the measurements into query-grounded motion evidence. Given the grounding results, it selects the measurements relevant to the query and expresses each as an explicit statement. The motion property identified during query grounding guides this selection. In \cref{fig:pipeline}, the rotation measured for the wheel at the beginning of the video is stated as a counterclockwise rotation of about a quarter turn. Each statement names the object and the time span, and gives the direction together with its magnitude. The evidence is the ordered collection of these statements,
\begin{equation}
 E_q=[\operatorname{Text}(m)\mid m\in\mathcal M_q],
 \label{eq:evidence_construction}
\end{equation}
where $\operatorname{Text}(m)$ is the statement for measurement $m$ and $\mathcal M_q$ denotes the measurements selected for the query $q$. The supplementary material provides recorded examples.

The VLM then answers from the original video $V$, the query $q$, and the evidence $E_q$,
\begin{equation}
 \hat a=\operatorname{VLM}(V,q,E_q).
 \label{eq:answering}
\end{equation}

\section{Experiments}
\label{sec:experiments}
\begin{figure*}[t]
\centering
\includegraphics[width=\textwidth]{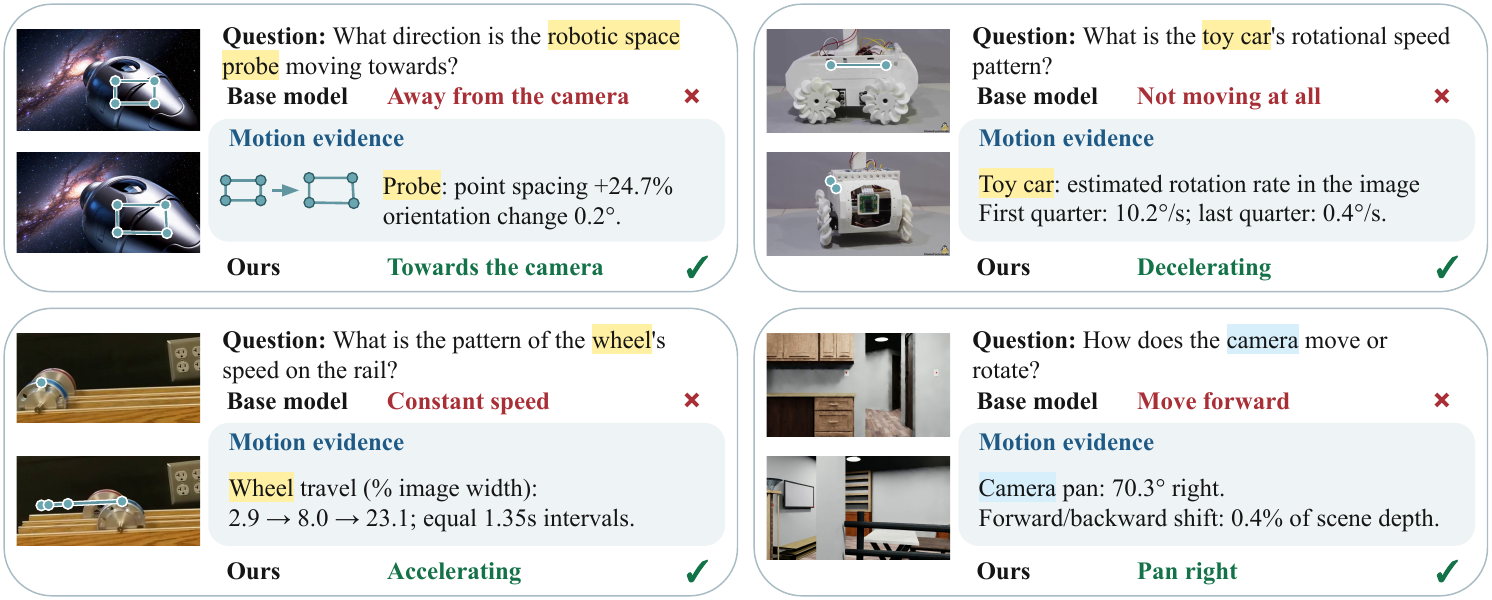}
\caption{\textbf{Examples of motion evidence.} Each example shows the query, the answer of the Baseline, the motion evidence, and the answer of our framework, using the same VLM. The evidence is abbreviated from the actual input. Frames are ordered from top to bottom, and the points and lines drawn on them visualize the tracked points.}
\label{fig:motion_examples}
\end{figure*}

\subsection{Experimental setup}
\label{sec:setup}
\paragraph{Models.}
The main comparison evaluates five answering backbones spanning 4B to 14B parameters, including Qwen2.5-VL-7B~\cite{qwen25vl}, Qwen3-VL-4B/8B~\cite{qwen3vl}, InternVL3-14B~\cite{internvl3}, and MiniCPM-V4.5-8B~\cite{minicpmv45}. Our framework uses frozen L4P~\cite{l4p} for 4D perception. Each answering backbone performs its own query grounding, object localization, temporal grounding, and evidence-guided answering.

\paragraph{Benchmarks.}
We evaluate motion and temporal understanding across object dynamics, action sequences, and viewpoint changes. TOMATO~\cite{tomato} tests motion direction, rotation, changes in speed and frequency, and trajectory patterns. VLM4D~\cite{vlm4d} examines object translation, rotation, and perspective awareness in real and synthetic videos. TVBench~\cite{tvbench} extends the evaluation to action counting, temporal ordering, and action localization. ChaChaBench~\cite{chachabench} and CameraBench~\cite{camerabench} complement these tasks with camera-motion recognition. Together, these benchmarks cover both motion properties and the temporal structure of video events.

We report option accuracy for multiple-choice tasks and both macro average precision (AP) and pooled binary accuracy for CameraBench.

\paragraph{Baselines.}
Each backbone is compared with four methods, all using 32 video frames. Baseline answers directly from the video. MaP~\cite{map} selects frames adaptively and overlays CoTracker3~\cite{cotracker3} point trajectories on them as a visual prompt. LLoVi~\cite{llovi} is adapted to use the same backbone for captioning frame segments and answering from their captions. SFT fine-tunes the answering model on 15K motion question-answering and captioning examples drawn from MotionSight~\cite{motionsight}, MotionBench~\cite{motionbench}, the CameraBench training split, and SSv2~\cite{ssv2}, with evaluation videos excluded. Our framework is training-free, whereas SFT is given this additional training data and updates model parameters. Training and extraction details are provided in the supplement.

\subsection{Main results}
\Cref{tab:main} reports the main results. Our framework improves over Baseline for all five backbones on all benchmarks. With Qwen3-VL-8B, accuracy increases from 31.40\% to 40.09\% on TOMATO, from 52.52\% to 56.05\% on TVBench, from 55.95\% to 59.91\% on VLM4D, and from 35.67\% to 70.00\% on ChaChaBench, while CameraBench macro AP increases from 36.10\% to 60.99\%. The improvements carry over to other model families. InternVL3-14B improves from 37.60\% to 48.65\% on TOMATO, and MiniCPM-V4.5-8B improves from 49.50\% to 54.68\% on VLM4D.

Our framework also compares favorably with the other baselines. With Qwen3-VL-8B on TOMATO, the training-free baselines MaP and LLoVi reach 32.61\% and 22.71\%, compared with 40.09\% for our framework. SFT uses additional training data and reaches 37.40\% on TOMATO and 57.65\% on VLM4D, while our training-free framework reaches 40.09\% and 59.91\%. \Cref{fig:motion_examples} shows examples in which the motion evidence changes the answer of the Baseline.

\paragraph{Inference cost.}
\Cref{tab:cost} reports the time per question. The time of our framework includes query grounding, 4D perception, and answering. Our framework takes 4.89\,s on TOMATO, 2.91\,s on TVBench, and 8.17\,s on VLM4D, compared with about 0.5\,s for Baseline. The other training-free methods are slower on most benchmarks. MaP takes 11.24\,s, 16.57\,s, and 5.53\,s because it tracks points densely over the video, and LLoVi takes more than 16\,s. Among the training-free methods, our framework is generally more efficient while also achieving higher accuracy.
\begin{table}[!htb]
\centering
\setlength{\tabcolsep}{2pt}
\small
\begin{tabular*}{\linewidth}{@{\extracolsep{\fill}}lrrr@{}}
\toprule
Method & TOMATO & TVBench & VLM4D \\
\midrule
Baseline & 0.50 & 0.53 & 0.52 \\
MaP & 11.24 & 16.57 & 5.53 \\
LLoVi & 16.38 & 18.99 & 16.27 \\
Ours & 4.89 & 2.91 & 8.17 \\
\bottomrule
\end{tabular*}
\captionsetup{justification=raggedright}
\caption{\textbf{Inference time per question} (seconds) with \mbox{Qwen3-VL-8B} on a single GPU.}
\label{tab:cost}
\end{table}

\begin{figure*}[t]
    \centering
    \includegraphics[width=0.88\textwidth]{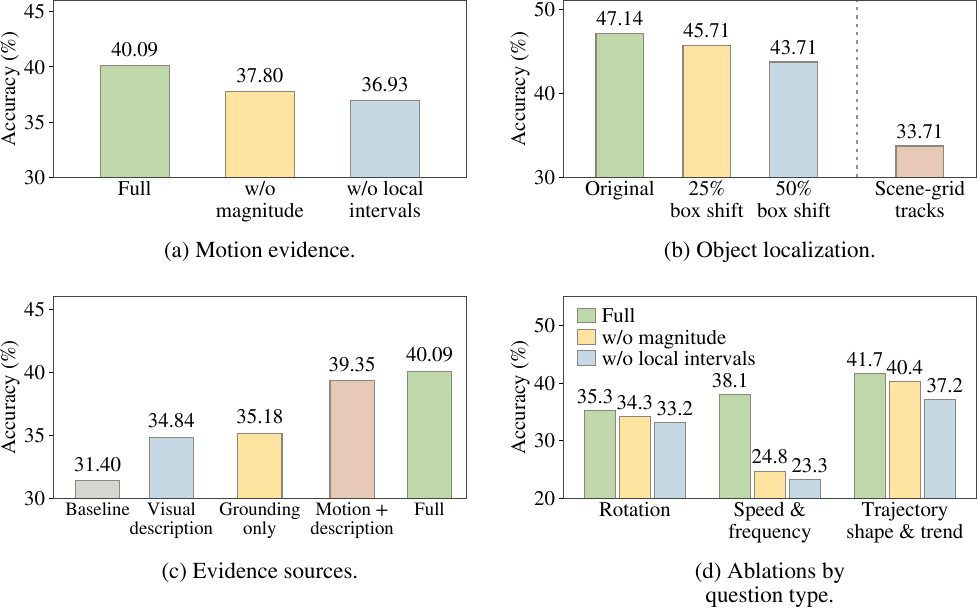}
    \caption{\textbf{Ablation of motion evidence} with Qwen3-VL-8B on TOMATO. (a) Removing magnitudes or local intervals from the evidence. (b) Shifting the object box or replacing object points with scene-grid points, on the 350 questions that use object-track measurements. (c) Measurements compared with grounding only and with a description generated by the VLM. (d) The ablations of (a) by question type. Panels (a) and (c) use all 1,484 questions.}
    \label{fig:tomato_ablation_localization}
\end{figure*}

\subsection{Ablation study and analysis}
We examine where the benefit of the motion evidence comes from and which parts of it matter. All variants use the same video frames and questions as the full framework. The analysis covers the source of the evidence, object localization, the magnitude and local intervals of the measurements, and the way the evidence is expressed.

\paragraph{Evidence sources.}
\begin{table}[t]
\centering
\setlength{\tabcolsep}{2pt}
\renewcommand{\arraystretch}{1.15}
\small
\begin{tabular*}{\linewidth}{@{\extracolsep{\fill}}lrrrr@{}}
\toprule
Model & \shortstack{Grounding\\only} & \shortstack{No\\magnitude} & \shortstack{Scene-grid\\tracks} & Full \\
\midrule
Qwen3-VL-4B & 34.16 & 37.94 & 37.13 & \textbf{40.43} \\
Qwen3-VL-8B & 35.18 & 37.80 & 36.93 & \textbf{40.09} \\
Qwen2.5-VL-7B & 28.37 & 31.74 & 30.86 & \textbf{34.77} \\
InternVL3-14B & 41.98 & 44.27 & 44.20 & \textbf{48.65} \\
MiniCPM-V4.5-8B & 32.14 & 34.57 & 35.18 & \textbf{36.79} \\
\bottomrule
\end{tabular*}
\caption{\textbf{Ablations across backbones.} Accuracy (\%) on all TOMATO questions. Grounding only keeps the grounding results and removes the measurements, No magnitude hides the magnitudes, and Scene-grid tracks replaces the object points with points on a fixed scene grid.}
\label{tab:cross_model}
\end{table}

The gain could come from the measurements themselves or simply from the additional context that accompanies them, and \cref{fig:tomato_ablation_localization}(c) separates the two for Qwen3-VL-8B on TOMATO. Providing only the grounding results without measurements reaches 35.18\%, and replacing the measurements with a motion description written by the same VLM reaches 34.84\%, compared with 31.40\% for Baseline and 40.09\% for the full evidence. In the first variant, the VLM still receives the names and boxes of the grounded objects. Giving the VLM both the measurements and its own description reaches 39.35\%. The measurements therefore provide information that the VLM does not obtain from grounding or from describing the video itself. \Cref{tab:cross_model} shows that removing the measurements lowers accuracy for all five backbones. \Cref{fig:motion_examples} shows examples where the Baseline misjudges the motion. With the motion evidence, the same VLM answers each of them correctly.

\paragraph{Object localization.}
\begin{table}[t]
\centering
\setlength{\tabcolsep}{2pt}
\footnotesize
\begin{tabular*}{\linewidth}{@{\extracolsep{\fill}}lrrr@{}}
\toprule
Object localization & TOMATO & TVBench & VLM4D \\
\midrule
Once & 36.52 & 52.15 & 55.45 \\
Over time (Full) & \textbf{40.09} & \textbf{56.05} & \textbf{59.91} \\
\bottomrule
\end{tabular*}
\caption{\textbf{Localizing the object over time} with Qwen3-VL-8B. Accuracy (\%) on different benchmarks.}
\label{tab:localization_time}
\end{table}

The measurements are meant to describe the queried object, so we perturb where they are taken on the 350 questions that use object-track measurements (\cref{fig:tomato_ablation_localization}(b)). Shifting the predicted box by 25\% or 50\% of its width and height before tracking lowers accuracy from 47.14\% to 45.71\% and 43.71\%. Replacing the object points with points on a fixed scene grid lowers it to 33.71\%. These grid points are placed at fixed image positions regardless of the object, so their motion reflects the scene and the camera rather than the queried object. The same replacement lowers accuracy for every backbone in \Cref{tab:cross_model}. The evidence thus tolerates moderate localization errors, but accuracy drops sharply when the tracked points no longer belong to the object. The object also has to be followed over time. As shown in \Cref{tab:localization_time}, when it is localized only once and not again at later frames, accuracy on the full TOMATO, TVBench, and VLM4D benchmarks falls from 40.09\%, 56.05\%, and 59.91\% to 36.52\%, 52.15\%, and 55.45\%.

\paragraph{Magnitude and local intervals.}
Each evidence statement gives the direction of motion together with its magnitude, and the measurements cover local intervals in addition to the whole time span. Both choices matter. As shown in \cref{fig:tomato_ablation_localization}(a), hiding the magnitudes of displacement, speed, and rotation while keeping their directions lowers accuracy from 40.09\% to 37.80\%, and keeping only the longest-span measurement of each object lowers it to 36.93\%. The first variant removes how large the motion is, and the second removes how it changes within the time span. For the other backbones, \Cref{tab:cross_model} shows a similar drop when the magnitudes are hidden.

\begin{table}[t]
\centering
\setlength{\tabcolsep}{2pt}
\renewcommand{\arraystretch}{1.15}
\small
\begin{tabular*}{\linewidth}{@{\extracolsep{\fill}}lrrrr@{}}
\toprule
Model & \shortstack{No local\\intervals} & \shortstack{No time\\labels} & Neither & Full \\
\midrule
Qwen3-VL-4B & 37.20 & 39.22 & 37.26 & \textbf{40.43} \\
Qwen3-VL-8B & 36.93 & 38.48 & 36.39 & \textbf{40.09} \\
Qwen2.5-VL-7B & 30.80 & 32.48 & 30.05 & \textbf{34.77} \\
InternVL3-14B & 44.61 & 46.02 & 44.14 & \textbf{48.65} \\
MiniCPM-V4.5-8B & 33.36 & 35.78 & 33.22 & \textbf{36.79} \\
\bottomrule
\end{tabular*}
\caption{\textbf{Local dynamics versus time labels.} Accuracy (\%) on all 1,484 TOMATO questions with each model's own grounding. Full uses complete evidence. Neither removes both local intervals and measurement-row time labels. Removing local intervals retains each block's longest-span measurement.}
\label{tab:temporal_factorial}
\end{table}

\Cref{tab:temporal_factorial} looks at the temporal part more closely by separating the local intervals from the time labels attached to each statement. For Qwen3-VL-8B, removing the local intervals lowers accuracy from 40.09\% to 36.93\%, whereas removing only the time labels lowers it to 38.48\%, and removing both is close to removing the local intervals alone. The same order holds for all five backbones. Measuring how the motion changes across the video therefore matters more than labeling when each measurement was taken. Together with the localization results above, this shows that the temporal side of the evidence lies in following the object and its motion through the video.

\paragraph{Role of each evidence component.}
The components of the evidence serve different questions (\cref{fig:tomato_ablation_localization}(d)). Questions about speed and frequency compare how strong the motion is at different times, so they need both magnitudes and local intervals. Their accuracy falls from 38.10\% to 24.76\% without magnitudes and to 23.33\% without local intervals. Questions about the shape or trend of a trajectory depend mainly on how the motion changes, falling from 41.70\% to 37.22\% without local intervals and to 40.36\% without magnitudes. Rotation questions change by one to two points. The examples in \cref{fig:motion_examples} show the same pattern. The speed of the wheel is judged from its travel over successive intervals, and the rotation of the toy car from its rotation rate at the beginning and at the end.

\paragraph{Expression of the evidence.}
\begin{table}[t]
\centering
\setlength{\tabcolsep}{2pt}
\renewcommand{\arraystretch}{1.15}
\small
\begin{tabular*}{\linewidth}{@{\extracolsep{\fill}}lrrr@{}}
\toprule
Model & \shortstack{Signed\\values} & \shortstack{Direction\\words only} & \shortstack{Direction words\\+ magnitude} \\
\midrule
Qwen3-VL-4B & 36.17 & 24.83 & \textbf{56.50} \\
Qwen3-VL-8B & 49.33 & 32.17 & \textbf{70.00} \\
Qwen2.5-VL-7B & 37.67 & 19.50 & \textbf{57.33} \\
InternVL3-14B & 43.67 & 32.50 & \textbf{65.67} \\
MiniCPM-V4.5-8B & 51.83 & 29.00 & \textbf{58.33} \\
\bottomrule
\end{tabular*}
\caption{\textbf{Expression of the evidence.} Accuracy (\%) on ChaChaBench. All columns use the same camera measurements and differ only in how they are written. Signed values are given with a stated sign convention. }
\label{tab:expression}
\end{table}

The same measurements can also be written in different ways. \Cref{tab:expression} keeps the camera measurements on ChaChaBench fixed and changes only their wording. For example, the same horizontal motion is written as right by 12\% of the image width in one form and as $+12\%$ with a stated sign convention in the other. Writing them as signed values with a stated sign convention, instead of direction words with magnitudes, lowers accuracy for every backbone, from 70.00\% to 49.33\% for Qwen3-VL-8B. Keeping the direction words but removing the magnitudes lowers it further to 32.17\%. A VLM therefore uses a measurement best when its direction is stated in words and its magnitude is kept, which is the form of our evidence. In the camera example of \cref{fig:motion_examples}, the magnitudes show that the pan dominates the small forward shift.

\section{Conclusion}
We presented a training-free framework that grounds video understanding in motion evidence derived from 4D visual geometry priors. Its grounding links geometric measurements to the object referenced by the query and to its spatial change over time, and the measurements are expressed as explicit motion evidence that the VLM uses together with the video. Across five benchmarks and five VLMs, this evidence yields consistent gains in motion understanding. Our analyses show that the gains depend on where the measurements are taken, on following the object over time, and on how the evidence is expressed. These findings suggest that frozen VLMs can make effective use of geometric measurements once the measurements are grounded in the query and expressed in language. Beyond motion, the same principle may extend to other outputs of perception models, such as scene layout and object interactions, which we leave for future work. We hope that this work encourages further study of how perception models can support VLMs through grounded evidence.

\clearpage
\linespread{1}\selectfont
\begingroup
\small
\raggedright
\bibliographystyle{unsrtnat}
\bibliography{references}
\endgroup

\onecolumn
\appendix
\renewcommand{\theHtable}{supp.\arabic{table}}
\renewcommand{\theHequation}{supp.\arabic{equation}}
\setcounter{table}{0}
\setcounter{equation}{0}
\renewcommand{\thetable}{S\arabic{table}}
\renewcommand{\theequation}{S\arabic{equation}}
\renewcommand{\thealgorithm}{S\arabic{algorithm}}
\crefname{appendix}{Appendix}{Appendices}
\Crefname{appendix}{Appendix}{Appendices}
\section*{Supplementary Material}
\section{Implementation and measurement conventions}
\label{sec:supp_implementation}
This section provides the implementation details mentioned in the main paper. \Cref{alg:motion_inference} first summarizes the inference procedure of our framework. For the measurements of \cref{sec:method}, the details include the point-count and coverage thresholds of displacement and speed, the fitting and temporal-coverage thresholds of rotation, and the decoding and numerical checks of camera poses. \Cref{tab:supp_thresholds} summarizes the criteria, which decide which predictions enter the evidence. For the comparison of \cref{sec:setup}, they include the training data and settings of SFT.

\begin{algorithm}[H]
\caption{Inference with motion evidence}
\label{alg:motion_inference}
\begin{algorithmic}[1]
\Require Video $V$, query $q$
\State Ground the objects, time span, and motion property of $q$
\If{$q$ refers to objects}
    \State Localize each object and initialize four points in its box
    \State Track their image positions, depths, and visibility
\EndIf
\If{$q$ concerns camera motion}
    \State Recover camera poses from rays and depth
\EndIf
\State Compute the measurements over the time span
\State Write the applicable measurements as evidence $E_q$
\State \Return the answer of the VLM to $(V,q,E_q)$
\end{algorithmic}
\end{algorithm}

\begin{table}[!htb]
\centering\small
\begin{tabular}{@{}p{0.17\linewidth}p{0.70\linewidth}@{}}
\toprule
Quantity & Criterion \\
\midrule
Point at a frame & Visibility at least 0.5, finite coordinates inside the image, frame not before the first localization \\
Displacement & At least two points valid in both frames \\
Speed & Adjacent frame pairs with at least two common points, temporal coverage at least 0.75 \\
Depth ratio & At least two common points with finite depth above $10^{-6}$ in both frames \\
Rotation fit & At least three common points, $\|X\|_F^2\geq10^{-5}$, no reflection, residual $e_{\rm fit}<0.02$, scale $0.25<\lambda^*<4$ \\
Rotation step & For a fit between adjacent frames, in addition scale $0.8\leq\lambda^*\leq1.25$ \\
Rotation summary & At least three fitted frame pairs, temporal coverage at least 0.75 \\
Camera pose & Finite pose and intrinsics, positive median depth, rotation determinant above 0.9, orthogonality error below 0.05 \\
\bottomrule
\end{tabular}
\caption{\textbf{Criteria of the measurements.} A measurement that does not satisfy its criterion is omitted from the evidence. Symbols are defined in the text.}
\label{tab:supp_thresholds}
\end{table}

\subsection{Video sampling and grounding}
The VLM and the 4D perception model use the same 32 sampled frames, and the timestamps in the evidence are given in seconds of the source video.

Query, object, and temporal grounding are performed by the VLM itself. They use the query without its answer choices. For an event described in the query, the VLM receives the sampled video and the temporal condition of the query and returns the start and the end of the event.

\subsection{Point initialization and correspondence}
For object $i$, let $a_i$ denote the sampled frame of its first localization, where the four tracking points of \cref{eq:point_init} are initialized. For point $j$ of object $i$ at frame $t$, $p_{ij,t}$ denotes its normalized image position, $z_{ij,t}$ its camera-relative depth, and $\pi_{ij,t}$ its predicted visibility. A point is valid at frame $t$ if $t\geq a_i$, $\pi_{ij,t}\geq0.5$, and both coordinates are finite and inside $[0,1]$. For frames $s$ and $t$, $\mathcal C_i(s,t)$ contains the points that are valid in both frames. The displacement $d_i(s,t)$ of \cref{eq:path_speed} is their coordinate-wise median and requires at least two common points. Its components are reported as percentages of the image width and height.

Object measurements are computed over the time span and over its local intervals, which are up to four consecutive parts of the time span.

\subsection{Path length, speed, and depth}
Let $I$ be a time span and $\tau_t$ the timestamp of frame $t$ in seconds. The eligible adjacent frame pairs are
\begin{equation}
 \mathcal A_i(I)=\{t\geq a_i\mid [\tau_t,\tau_{t+1}]\subseteq I,\ \tau_{t+1}>\tau_t\}.
\end{equation}
The subset $\mathcal T_i(I)$ of \cref{sec:object} keeps the pairs with at least two common points. Path length sums $\|d_i(t,t+1)\|_2$ over this subset, and speed divides it by the duration covered by the same pairs. For any retained subset $\mathcal B\subseteq\mathcal A_i(I)$, the temporal coverage is
\begin{equation}
 \operatorname{cov}_i(\mathcal B,I)=
 \frac{\sum_{t\in\mathcal B}(\tau_{t+1}-\tau_t)}
 {\sum_{t\in\mathcal A_i(I)}(\tau_{t+1}-\tau_t)}.
 \label{eq:supp_coverage}
\end{equation}
Speed is given to the VLM only when the coverage of $\mathcal T_i(I)$ is at least $0.75$. In the evidence, path length and speed are written in percent of the image size and percent of the image size per second.

The depth ratio is the median of $z_{ij,t}/z_{ij,s}$ over the common points whose depths are finite and greater than $10^{-6}$ in both frames, and it requires at least two such points.

\subsection{In-plane rotation and angular speed}
Rotation uses the arrangement of the corresponding points and not the displacement of their center. For image width $W$ and height $H$, positions are rescaled by $\operatorname{diag}(1,H/W)$ so that both axes use the same unit. Centering the matched positions in the two frames gives the row matrices $X$ and $Y$. The singular value decomposition $X^\top Y=U\Sigma V^\top$ yields
\begin{equation}
 R_{\rm row}=UV^\top,\qquad
 \lambda^*=\frac{\operatorname{tr}(\Sigma)}{\|X\|_F^2}.
\end{equation}
Here $R_{\rm row}$ aligns row-vector coordinates, and the rotation of \cref{eq:rotation_fit} is $R^*=R_{\rm row}^\top$. A fit requires at least three common points and $\|X\|_F^2\geq10^{-5}$, and reflections with $\det(R_{\rm row})<0$ are rejected. For $n$ common points, the fitting residual is
\begin{equation}
 e_{\rm fit}=\frac{\|\lambda^* XR_{\rm row}-Y\|_F}{\sqrt n}.
\end{equation}
A fit between the two ends of an interval is used if $e_{\rm fit}<0.02$ and $0.25<\lambda^*<4$. A fit between adjacent frames additionally requires $0.8\leq\lambda^*\leq1.25$.

The angle between two frames is $\theta_i(s,t)=\operatorname{atan2}(R^*_{21},R^*_{11})$, and positive angles denote clockwise rotation because image coordinates increase rightward and downward. Let $\mathcal R_i(I)$ contain the eligible adjacent pairs whose fits satisfy these conditions. The accumulated rotation and the angular speed are
\begin{equation}
 \begin{aligned}
 \Theta_i(I)&=\sum_{t\in\mathcal R_i(I)}\theta_i(t,t+1),\\
 \omega_i(I)&=\operatorname*{median}_{t\in\mathcal R_i(I)}
 \frac{|\theta_i(t,t+1)|}{\tau_{t+1}-\tau_t}.
 \end{aligned}
 \label{eq:temporal_rotation}
\end{equation}
This summary requires at least three fitted pairs and a temporal coverage of at least $0.75$. It is computed for the time span and for each of its local intervals, which shows changes in the direction and speed of rotation. Angles are converted to degrees for the evidence.

\subsection{Camera pose and coordinate conventions}
Camera rays and depth maps are decoded into camera-to-world rotations $R_t^c$ and centers $c_t$. Each clip keeps its own coordinate system. With the initial frame $t_0$ of the clip and its median predicted depth $\bar D$, the relative poses $\widetilde c_t$ and $\widetilde R_t^c$ follow \cref{eq:camera_pose}, and translation is reported in units of the scene depth.

Camera coordinates use $x$ to the right, $y$ downward, and $z$ forward. Let $f$ be the third column of $\widetilde R_t^c$, which is the forward direction of the camera in the axes of the initial camera. The angles are
\begin{align}
 \theta_{\rm pan}&=\operatorname{atan2}(f_x,f_z),\\
 \theta_{\rm tilt}&=\operatorname{atan2}(-f_y,\sqrt{f_x^2+f_z^2}),\\
 \theta_{\rm roll}&=\operatorname{atan2}(\widetilde R_{21}^c,\widetilde R_{11}^c).
\end{align}
A camera record is used only if its poses and intrinsics are finite, the median depth is positive, the determinant of each rotation is above $0.9$, and the largest deviation of a rotation from orthogonality is below $0.05$.

\subsection{Training details of SFT}
\label{sec:supp_sft}
SFT fine-tunes each backbone on about 15K training examples, whose sources are listed in \cref{tab:supp_training_data}. Evaluation videos are excluded from the pool. Training uses the video and the reference answer, and the loss is applied only to the answer tokens. LoRA adapts the attention projections, and the visual encoder remains frozen. \Cref{tab:supp_sft_settings} lists the settings. The model after the final step is evaluated, and no checkpoint is selected on the evaluation benchmarks.

\begin{table}[!htb]
\small
\begin{minipage}[t]{0.5\linewidth}
\vspace{0pt}\centering
\begin{tabular}{lr}
\toprule
Training source & Examples \\
\midrule
MotionSight question answering & 8,276 \\
MotionBench captions & 4,403 \\
CameraBench training split & 1,155 \\
SSv2 direction questions & 1,288 \\
\midrule
Total & 15,122 \\
\bottomrule
\end{tabular}
\caption{\textbf{Training pool of SFT.} The SSv2 questions about direction are derived from its training videos.}
\label{tab:supp_training_data}
\end{minipage}\hfill
\begin{minipage}[t]{0.46\linewidth}
\vspace{0pt}\centering
\begin{tabular}{lr}
\toprule
Setting & Value \\
\midrule
Optimizer & AdamW \\
Learning rate & $2\times10^{-5}$ \\
Weight decay & 0.01 \\
Optimizer steps & 1,200 \\
Gradient accumulation & 8 \\
Warmup steps & 30 \\
Schedule & Cosine, floor 0.1 \\
Gradient clipping & 1 \\
LoRA rank & 16 \\
Seed & 42 \\
\bottomrule
\end{tabular}
\caption{\textbf{Settings of SFT.}}
\label{tab:supp_sft_settings}
\end{minipage}
\end{table}

\section{Clarification, significance, and scope}
\label{sec:supp_clarification}

\paragraph{Significance of motion understanding.}
Many questions about a video concern motion. They ask which way an object moves, whether it speeds up or slows down, whether it rotates, whether it comes closer, and how the camera itself moves. The wheel in \cref{fig:teaser} is a real example from the TOMATO benchmark. It is one instance of this general capability and not a task of its own. Deciding that the wheel accelerates requires comparing how far it travels over successive time intervals, which cannot be read from the appearance of any single frame.

These judgments matter wherever a wrong reading of motion changes the decision that follows. A robot or an embodied agent has to tell whether an object is approaching or receding and how its own viewpoint moves. A driving or traffic-monitoring system has to tell a vehicle that accelerates from one that brakes. Sports and skill analysis depends on direction, rotation, and tempo. Assistive video description and video search depend on stating correctly what moves where and how the camera moves. Recent benchmarks such as TOMATO, VLM4D, and CameraBench show that current VLMs are unreliable on these questions. In \cref{tab:main}, the Baseline accuracy of five recent VLMs lies between 25.61\% and 37.60\% on TOMATO and between 18.67\% and 35.67\% on the twelve-way camera-motion questions of ChaChaBench. The paper studies this capability on video question answering benchmarks.

\paragraph{Meaning of 4D motion evidence.}
The term 4D refers to three-dimensional geometry over time. A 4D perception model takes a video and predicts point tracks, depth, and camera rays. These predictions describe where scene points are in each frame, how far they are from the camera, and how the camera is oriented. We use the frozen L4P model for this purpose. Motion evidence is a short list of explicit statements derived from these predictions for the object that the query asks about. Each statement names the object and the time span and gives the direction of the motion together with its magnitude. The evidence in \cref{fig:teaser}, for example, states that the wheel moves right by 2.9\%, 8.0\%, and 23.1\% of the image width over three consecutive intervals of 1.35\,s. Grounding video understanding in 4D motion evidence therefore means that the VLM answers from the video together with such measured statements.

\paragraph{Query, object, and temporal grounding.}
Grounding links a phrase of the query to what it refers to in the video. The framework uses three steps with different targets (\cref{sec:grounding}). Query grounding reads only the text of the query and identifies the objects it mentions, its temporal reference, and the motion property it asks about. Object grounding then links each object phrase to image regions. The VLM predicts a bounding box in a frame where the object is visible and localizes the same object again at evenly spaced later frames. Object grounding thus determines where the object is in the image, at several moments of the video. Temporal grounding links the temporal phrase of the query to a time span of the video, given by a start and an end time. It thus determines when the queried motion takes place. A query without a temporal reference uses the whole video.

In \cref{fig:pipeline}, the query asks how the wheel rotates at the beginning. Query grounding extracts the wheel, the beginning, and rotation. Object grounding returns a box around the wheel, in which the tracked points are initialized. Temporal grounding returns the first part of the video, over which the rotation is measured.

\paragraph{Relation to existing approaches.}
Two groups of methods are closest to ours. The first trains VLMs with motion-centric or geometry-aware supervision. Such training changes the model and has to be repeated for every backbone. Our framework is training-free. It needs no training data and no fine-tuning, which makes it lightweight to adopt, and it transfers to a different VLM without retraining. The same framework is applied to five VLMs without modification. With Qwen3-VL-8B, it reaches 40.09\% on TOMATO, compared with 37.40\% for SFT, which uses additional training data (\cref{tab:main}).

The second group is visual prompting. MaP tracks a regular grid of points over the frame, keeps the points that move, and overlays their trajectories on selected frames as visual marks. It conveys motion to the VLM through these drawn trajectories. Our framework differs in two ways. First, it is guided by the query. Query grounding identifies the object, the time span, and the motion property that the query asks about, so the measurements are taken on the queried object and not on arbitrary points of the scene. Second, it provides richer motion information. The evidence gives the displacement, speed, in-plane rotation, change in depth, and camera motion, each with its direction, its magnitude, and its change over local intervals. With Qwen3-VL-8B on TOMATO, MaP reaches 32.61\% and our framework reaches 40.09\% (\cref{tab:main}). The analysis confirms the role of the grounding. When the same perception model tracks points on a fixed scene grid instead of the queried object, accuracy on the questions that use object tracks falls from 47.14\% to 33.71\% (\cref{fig:tomato_ablation_localization}(b)).

\paragraph{Source of the gains.}
The ablations of the main paper confirm that the gains come from the measured evidence. On TOMATO with Qwen3-VL-8B, giving the VLM only its grounding results reaches 35.18\%, and giving it a motion description written by the same VLM reaches 34.84\%, compared with 31.40\% for Baseline and 40.09\% with the measured evidence (\cref{fig:tomato_ablation_localization}(c)). The remaining ablations isolate what makes the evidence effective. The measurements have to come from the queried object (\cref{fig:tomato_ablation_localization}(b)), the object has to be localized again over time (\cref{tab:localization_time}), magnitudes and local intervals both contribute (\cref{fig:tomato_ablation_localization}(a) and \cref{tab:temporal_factorial}), and direction words with magnitudes are used better than signed values (\cref{tab:expression}). The main ablations are repeated for all five backbones in \cref{tab:cross_model,tab:temporal_factorial,tab:expression}.

\paragraph{Fairness of the comparison.}
Within each backbone, all methods answer from 32 frames. Baseline, MaP, LLoVi, and our framework are training-free and use the same frozen weights, while SFT updates the model with about 15K additional training examples (\cref{sec:supp_sft}). Each VLM performs its own query, object, and temporal grounding, and no stronger external model assists it. The additional computation is reported in \cref{tab:cost}, where our framework is faster than LLoVi on all three benchmarks and faster than MaP on two of them.

\paragraph{Robustness to localization and perception errors.}
The evidence depends on the boxes predicted by the VLM and on the predictions of the perception model. Three properties limit the effect of their errors. First, predictions enter a measurement only if they pass the visibility, point-count, coverage, and fitting criteria of \cref{sec:supp_implementation}, and a measurement that fails them is omitted. Second, moderate localization errors are tolerated. Shifting the box by 25\% or 50\% of its size before tracking lowers accuracy from 47.14\% to 45.71\% and 43.71\% (\cref{fig:tomato_ablation_localization}(b)). Third, the evidence is given together with the video and not in place of it, so the VLM can still rely on what it sees.

\paragraph{Benchmarks and evaluation scope.}
The evaluation covers motion understanding in videos from several sides. For object motion, TOMATO and VLM4D test direction, translation, rotation, changes in speed and frequency, trajectory patterns, and perspective awareness, in real and synthetic videos. For the temporal structure of events, TVBench tests action counting, temporal ordering, and action localization. For camera motion, ChaChaBench and CameraBench test the recognition of how the camera itself moves. On all five benchmarks, our framework is compared with four methods on five VLMs from three model families (\cref{tab:main}).

\section{Evidence construction and recorded examples}
\label{sec:supp_inference}
This section describes how the measurements are selected and written as evidence (\cref{sec:evidence}) and provides the recorded examples referred to there.

\subsection{Selecting and expressing measurements}
Each measurement is associated with an object or a camera clip, a time span, a reference frame, and a unit. Selection keeps the measurements that apply to the grounded object, time span, and motion property. For queries about direction, the evidence lists the displacement over the time span and its intervals. For queries about speed, rotation, or the shape of a trajectory, the evidence lists the measurements of the object over the time span and its local intervals. A statement can list several components of the same motion, such as displacement and speed, so that they can be read together.

The statements are written with fixed templates. The signs of horizontal and vertical displacement become right or left and down or up, and the signs of angles become clockwise or counterclockwise. Every statement carries the time span of its measurement, and the header of each object keeps its name and its first localization. The evidence also explains the coordinates and units. Camera statements are grouped by clip and are expressed in the coordinates of the first camera of the clip.

\subsection{Recorded examples}
\paragraph{Object evidence.}
The following statements are recorded from the run of Qwen3-VL-8B on a TOMATO question that asks for the pattern of a basketball's speed. They give the displacement and the speed of the ball over the whole time span and over its four local intervals. The other measurements of the same intervals are omitted here.
\begin{evidencequote}
Target \#1: basketball; anchor sampled frame 0.\par
0.00-5.97s: screen displacement right 66.1 percent width; up 4.1 percent height; sampled screen-path speed 11.18 percent image/s.\par
0.00-1.53s: screen displacement right 42.1 percent width; up 1.6 percent height; sampled screen-path speed 27.52 percent image/s.\par
1.53-3.07s: screen displacement right 18.9 percent width; up 1.9 percent height; sampled screen-path speed 12.07 percent image/s.\par
3.07-4.62s: screen displacement right 5.0 percent width; up 0.7 percent height; sampled screen-path speed 3.35 percent image/s.\par
4.62-5.97s: screen displacement right 0.2 percent width; up 0.2 percent height; sampled screen-path speed 0.61 percent image/s.
\end{evidencequote}
The header ties the statements to the basketball. The first statement covers the whole time span, and the four local intervals show that the displacement and the speed decrease from one interval to the next. The Baseline answers that the speed is constant. With this evidence, the same VLM answers that the ball decelerates, which is correct.

\paragraph{Camera evidence.}
The following statements are recorded from the run of Qwen3-VL-8B on a question that asks how the camera moves. They are abbreviated to the rotation of the camera over the first clip, relative to its first frame.
\begin{evidencequote}
Independent window 0.00-1.77s. Axes are those of its first camera.\par
0.00-0.47s: camera pan left 1.0 degrees; camera tilt down 0.1 degrees; camera roll clockwise 15.8 degrees.\par
0.00-0.93s: camera pan left 1.7 degrees; camera tilt 0 degrees at displayed precision; camera roll clockwise 33.8 degrees.\par
0.00-1.40s: camera pan left 1.4 degrees; camera tilt down 0.2 degrees; camera roll clockwise 54.7 degrees.\par
0.00-1.77s: camera pan left 1.2 degrees; camera tilt down 0.3 degrees; camera roll clockwise 70.6 degrees.
\end{evidencequote}
The roll grows steadily to 70.6 degrees, while the pan and the tilt stay below two degrees. The Baseline answers that the camera rolls counterclockwise. With this evidence, the same VLM answers that it rolls clockwise, which is correct. Keeping the magnitude next to the direction lets the VLM distinguish the dominant motion from small secondary components, as in the camera example of \cref{fig:motion_examples}.

\paragraph{Failure case.}
In some cases the motion evidence is correct, but the VLM still follows its visual impression. The following question from the run of Qwen3-VL-8B is one example.
\begin{evidencequote}
\textbf{Question:} What direction is the bus moving towards?\par
A. right \quad B. no bus there \quad C. left \quad D. not moving\par
\textbf{Reference answer:} A. right\par
\textbf{Baseline:} C. left\par
\textbf{Motion evidence:}\par
\#1 bus $|$ 0.00-5.00s (net span): RGB SCREEN displacement 25.4\% image width RIGHT.\par
\#1 bus $|$ 0.00-1.25s (subinterval): RGB SCREEN displacement 5.7\% image width RIGHT.\par
\#1 bus $|$ 1.25-2.54s (subinterval): RGB SCREEN displacement 12.8\% image width RIGHT and 3.0\% image height UP.\par
\#1 bus $|$ 2.54-3.83s (subinterval): RGB SCREEN displacement 3.8\% image width RIGHT.\par
\#1 bus $|$ 3.83-5.00s (subinterval): RGB SCREEN displacement 3.0\% image width RIGHT and 1.8\% image height DOWN.\par
\textbf{Ours:} C. left
\end{evidencequote}
The evidence supports option A. It states that the bus moves to the right in every interval, by 25.4\% of the image width in total. The VLM nevertheless answers C, the same answer that it gives without the evidence. In this case the VLM follows its visual impression and not the measurement.

\end{document}